\documentclass[letterpaper]{article} 
\usepackage{aaai2027}  
\usepackage[hyphens]{url}  
\usepackage{graphicx} 
\usepackage{natbib}  
\usepackage{caption} 
\usepackage{algorithm}
\usepackage{algorithmic}
\usepackage{amsmath,amsfonts}
\usepackage{array}
\usepackage[caption=false,font=normalsize,labelfont=sf,textfont=sf]{subfig}
\usepackage{textcomp}
\usepackage{verbatim}
\usepackage{cleveref}
\usepackage{multirow}
\usepackage{xcolor}
\usepackage{colortbl}

\usepackage{newfloat}
\usepackage{listings}
\DeclareCaptionStyle{ruled}{labelfont=normalfont,labelsep=colon,strut=off} 
\floatstyle{ruled}
\newfloat{listing}{tb}{lst}{}
\floatname{listing}{Listing}

\usepackage{booktabs}

\title{Micro-Dynamic Diffusion: Learning 4D Micro-Expression Dynamics via One-Step Conditional Denoising}

\author{
    Jialiang Sun\textsuperscript{\rm 1}\equalcontrib,
    Jinsheng Wei\textsuperscript{\rm 1}\equalcontrib\corresponding,
    Haoyu Chen\textsuperscript{\rm 2},
    Yante Li\textsuperscript{\rm 3, \rm 4},
    Mengting Wei\textsuperscript{\rm 2},
    Guanming Lu\textsuperscript{\rm 1},
    Guoying Zhao\textsuperscript{\rm 2,\rm 5}
}

\affiliations{
    \textsuperscript{\rm 1}Jiangsu Key Laboratory of Intelligent Information Processing and Communication Technology, Nanjing University of Posts and Telecommunications, Nanjing, China\\
    \textsuperscript{\rm 2}Center for Machine Vision and Signal Analysis, University of Oulu, Finland\\
    
    \textsuperscript{\rm 3}Agricultural Information Institute, Chinese Academy of Agricultural Sciences, Beijing, China\\
    \textsuperscript{\rm 4}Zhongyuan Research Center, Chinese Academy of Agricultural Sciences, Xinxiang, China\\
    \textsuperscript{\rm 5}ELLIS Institute Finland\\
    
    \{1024010316, weijs, lugm\}@njupt.edu.cn,
    \{chen.haoyu, mengting.wei, guoying.zhao\}@oulu.fi,
    liyante@caas.cn
}

\begin{document}

\maketitle

\begin{abstract}
The core challenge of 4D micro-expression recognition (4DMER) lies in modeling extremely subtle and brief facial dynamics. Conventional discriminative methods often lack explicit modeling of micro-expression (ME) intensity evolution and primarily rely on coarse-grained category supervision for dynamic learning. This creates a semantic gap, as emotion labels provide limited guidance for fine-grained facial muscle movements. Moreover, noise in 3D observations further hinders the modeling of subtle dynamics. To address these issues, conditional Denoising Diffusion Probabilistic Models (DDPMs) provide a new perspective, as their conditional denoising mechanism offers dense learning constraints and their corruption-reconstruction paradigm can improve robustness to noise. Different from existing sample-generation-oriented DDPMs, we demonstrate that the reverse diffusion process can be transformed from target-guided sample synthesis into intensity-guided micro-dynamic modeling by replacing externally specified conditions with internal ME intensity transition features. Based on this insight, we propose Micro-Dynamic Diffusion (MdDiff), which exploits the progressive multi-scale corruption of DDPMs to provide dense feature-level constraints and explicitly model subtle facial deformations during low-to-high intensity transitions, producing micro-dynamic representations with enhanced discriminability. Benefiting from the DDPM noise formulation, MdDiff exhibits improved robustness toward noisy inputs. Meanwhile, it maintains DDPM training but achieves efficient inference through one reverse denoising step. Extensive experiments demonstrate that MdDiff effectively captures subtle facial deformations and achieves competitive results.
\end{abstract}

\begin{links}
    \link{Project Page}{https://jialiangsun-alex.github.io/MdDiff/}
\end{links}

\section{Introduction}

\begin{figure*}[t]
  \centering
  \includegraphics[width=\textwidth]{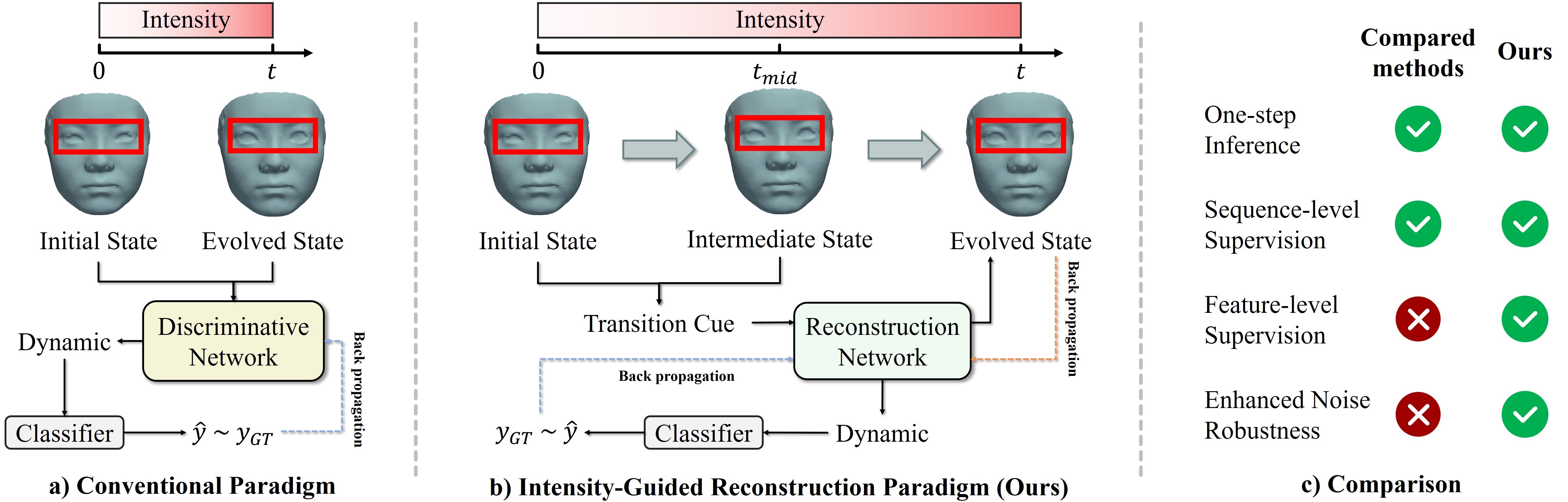}
  \caption{Comparison of paradigms for micro-dynamic modeling.
    \textbf{a)} Conventional paradigm relies on deep networks to implicitly model facial dynamics from discrete facial states under only sequence-level supervision.
    \textbf{b)} Our intensity-guided reconstruction paradigm learns transition cues from low-intensity observations to reconstruct their high-intensity states, enabling dense feature-level supervision for explicit ME intensity evolution modeling. 
    \textbf{c)} Key property comparison with the conventional paradigm.
  }
    \label{fig:ME_paradigm}
\end{figure*}

Micro-expressions (MEs) are brief and involuntary facial expressions with extremely low intensity, which often reveal concealed emotional states and have attracted increasing attention in affective computing and computer vision \cite{wei2026micro-au,jingting2025Could}. 4D micro-expression recognition (4DMER) leverages temporally evolving 3D facial scans to capture facial geometry and dynamic deformations, providing a richer representation of subtle spatio-temporal expression changes \cite{wei2025temporal}. With potential applications in affective computing, psychological assessment, deception analysis, and human–computer interaction \cite{yang2026saynext,lian2025affectgpt,wang2026zero}, 4DMER has emerged as a promising direction for fine-grained emotion understanding \cite{shuai2025advances,chen2023smg}.

As shown in Figure~\ref{fig:ME_paradigm}, existing 4DMER frameworks mainly follow a discriminative paradigm, where extracted frame-wise representations are adaptively refined by deep networks under coarse-grained sequence-level supervision \cite{wei2025temporal}. However, discrete labels only provide high-level semantic categories and lack explicit information about fine-grained facial muscle movements, resulting in a supervision semantic gap \cite{fan2023selfme}. Moreover, the adaptive learning process may bias the network toward static appearance rather than dynamics, making the modeling of temporal evolution implicit and insufficiently supervised \cite{liu2024tgmae}. In real-world scenarios, noise in 3D observations further obscures subtle facial dynamics, posing additional challenges for dynamic modeling \cite{paysan20093d}.

Conditional DDPMs have shown effectiveness in 3D generation tasks \cite{go2026text}. Beyond generation, we reveal their potential for addressing the challenges of ME micro-dynamic modeling. Firstly, the denoising objective of DDPMs requires reconstruction of clean representations from corrupted inputs, providing dense feature-level learning constraints \cite{ho2020denoising, baranchuk2021label}. 
Secondly, their progressive multi-scale corruption design enables representations to be optimized over a continuous noise space rather than isolated noise levels, improving robustness to input noise of various scales \cite{qu2025end}. 
Based on this insight, we propose a diffusion-based reconstruction paradigm that exploits ME intensity transition cues to reconstruct high-intensity states from low-intensity observations, thereby explicitly modeling ME evolution.

\begin{figure}[t]
  \centering
  \includegraphics[width=0.47\textwidth]{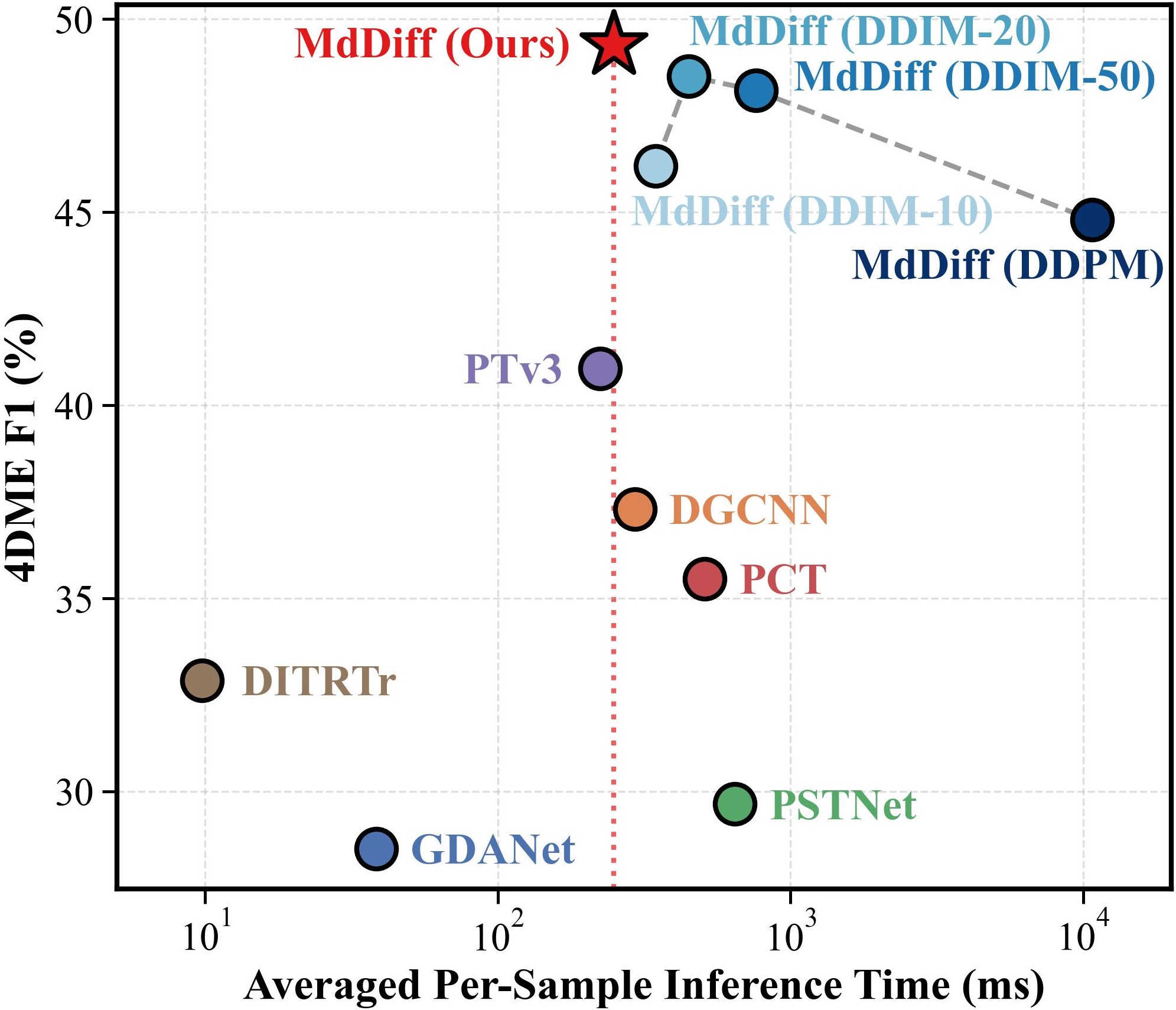}
  \caption{Performance and efficiency comparison on the 4DME dataset. MdDiff achieves the best F1 score with inference efficiency close to non-DDPM methods and reduces latency compared to DDPM-style baselines. MdDiff achieves a favorable trade-off between performance and efficiency.}
    \label{fig:teaser}
\end{figure}

Nevertheless, directly applying DDPM noise systems to latency-sensitive tasks remains intractable \cite{croitoru2023diffusion}. As shown in Figure~\ref{fig:teaser}, the iterative denoising process of DDPMs requires repeated network forward passes, introducing inference latency. However, the additional computational cost can outweigh the benefits for 4DMER. Although recent acceleration strategies alleviate the sampling burden of DDPMs, they cannot eliminate the need for iterative denoising \cite{song2020denoising, lu2022dpm}.

To explore this potential while avoiding the inherent drawback of conventional iterative denoising, we redesign the diffusion formulation for micro-dynamic modeling. 
Specifically, we depart from existing conditional generative DDPMs that rely on externally specified conditions and instead introduce internally learned ME intensity transition cues as conditioning signals, enabling diffusion models to learn ME dynamics. Based on this reformulation and the proposed reconstruction paradigm, we propose Micro-Dynamic Diffusion (MdDiff), a diffusion-based framework for explicitly modeling the intensity evolution of MEs.
By reconstructing high-intensity states, MdDiff provides dense feature-level constraints for micro-dynamic learning, while the progressive multi-scale perturbation during diffusion training further enhances the robustness of the learned dynamic representations.
MdDiff follows the standard DDPM training procedure yet requires only one reverse step at inference, effectively avoiding the latency overhead of conventional iterative-denoising-based variants.

The main contributions are summarized as follows:
\begin{itemize}
    \item We revisit the DDPM noise system from the perspective of denoising conditions, and to the best of our knowledge, present the first evidence of its potential for 4D micro-expression dynamic modeling, with its effectiveness extensively validated through experiments.

    \item We propose an intensity-guided reconstruction paradigm for ME dynamic modeling, which provides dense feature-level supervision by reconstructing high-intensity states from low-intensity observations.

    \item Based on the proposed paradigm, we propose Micro-Dynamic Diffusion (MdDiff), a framework that leverages the DDPM noise system to model intensity evolution of ME point cloud sequences, yielding discriminative dynamic representations with enhanced noise robustness.
    
    \item MdDiff requires only one step for inference, achieving higher efficiency and better performance than conventional iterative-denoising-based variants.
\end{itemize}

\section{Related Work}

\subsection{ME Micro-Dynamic Modeling}
In 2D-representation-based MER, recent studies have explored reconstruction-based methods to alleviate insufficient supervision and implicit dynamic modeling in conventional MER methods \cite{cai2024mfdan, song2024microexpression, wang2024htnet, Jingting2026FED-PsyAU, wei2024geometric, jiehua2026Multiscale, wei2023prior}. For example, SelfME \cite{fan2023selfme} learns motion representations through sparse keypoint displacement estimation and dense motion-field-guided reconstruction. TGMAE \cite{liu2024tgmae} performs spatio-temporal feature reconstruction under a temporal Gaussian masking strategy.
In contrast, we propose a reconstruction paradigm that reconstructs high-intensity states from low-intensity observations, explicitly modeling ME intensity evolution.

From another perspective, existing 4DMER methods still suffer from the semantic gap of supervision and typically rely on 2D proxy representations to model 3D facial dynamics, followed by implicit dynamic learning with deep networks \cite{wei2026point, behzad2025affectvlm, wei2025temporal}. Recent work \cite{wei2025latentmag} further explores 3D motion magnification to improve ME dynamic modeling through additional preprocessing procedures. In contrast, we directly model 3D point cloud sequences and explicitly capture ME evolution through low-to-high intensity reconstruction within a diffusion-based framework, producing noise-robust dynamic representations.

\subsection{Diffusion Models as Representation Learners}

Beyond sample synthesis, DDPMs have shown strong representation learning capability through denoising features \cite{han2025feature, stracke2025cleandift, yang2023diffusion, hudson2024soda}. 
Inspired by this, diffusion-based frameworks have been adopted in various discriminative tasks, including object detection \cite{chen2023diffusiondet}, action detection \cite{nag2023difftad}, action segmentation \cite{liu2023diffusion}, and semantic segmentation \cite{qu2025end}. 

However, these methods primarily target generic visual understanding and have not explored the potential of diffusion for subtle facial deformation modeling. In contrast, MdDiff leverages the DDPM noise system to model ME intensity evolution, yielding discriminative dynamic representations with enhanced robustness to multi-scale noise perturbations.

\begin{figure*}[t]
  \centering
  \includegraphics[width=\textwidth]{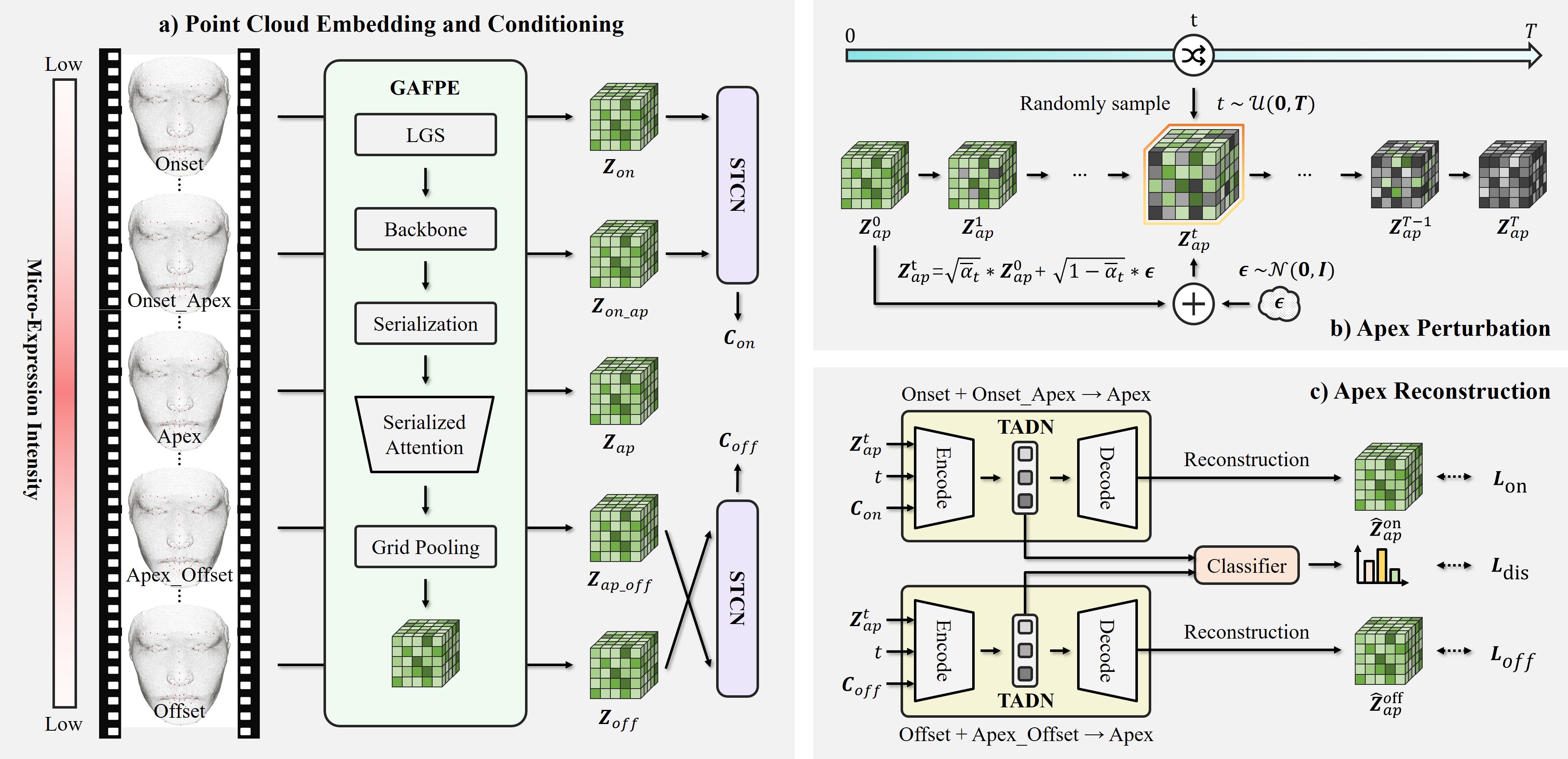}
  \caption{Overview of the MdDiff framework. \textbf{a)} GAFPE constructs a geometry-consistent latent space that preserves facial structures. STCN then extracts intensity transition cues from both diffusion streams to condition the reverse diffusion process. \textbf{b)} A forward Markov noising process perturbs the apex representation $\mathbf{Z}_{\mathrm{ap}}$ according to a predefined noise schedule. \textbf{c)} The reconstruction is performed in two complementary streams: $\text{Onset} + \text{Onset\_Apex} \to \text{Apex}$ and $\text{Offset} + \text{Apex\_Offset} \to \text{Apex}$. 
  A shared TADN reconstructs clean apex representations $\mathbf{Z}_{\mathrm{ap}}$ in both streams from corrupted apex features, conditioned on the cues ($\mathbf{C}_{\mathrm{on}}$ and $\mathbf{C}_{\mathrm{off}}$) provided by STCN. Since the clean apex representation is unavailable, TADN is forced to reconstruct it from the learned transition cues, thereby capturing ME dynamics. The intermediate TADN features from the two diffusion streams are averaged and projected by an MLP to obtain the recognition result.}
    \label{fig:framework}
\end{figure*}

\section{Methodology}
MEs exhibit a characteristic intensity evolution from onset (low) to apex (high) and then offset (low) \cite{ben2021video}. We reformulate ME dynamics as two low-to-high transitions, allowing the model to focus on subtle deformation during intensity increase. The \emph{onset-to-apex} and \emph{offset-to-apex} transitions are modeled as complementary streams to mitigate the bias of a single transition pathway. Guided by this idea, we propose Micro-Dynamic Diffusion (MdDiff), as illustrated in Figure~\ref{fig:framework}, which consists of three key components: a Geometry-Aware Facial Point Embedding (GAFPE) module, a State Transition Conditioning Network (STCN), and a Transition-Aware Denoising Network (TADN).

\subsection{Geometry-Aware Facial Point Embedding}
As illustrated in Figure~\ref{fig:framework}, the proposed Geometry-Aware Facial Point Embedding (GAFPE) consists of three stages: landmark-guided sampling, geometry-aware latent construction, and spatial regularization.

Existing 4D ME methods typically represent each sequence using three key frames, namely onset, apex, and offset \cite{wei2025multi}. To explicitly characterize intensity transitions, we further introduce two intermediate frames located at the temporal midpoint between onset and apex and that between apex and offset, resulting in a five-frame sequence: 
\begin{equation}
\mathcal{S}
=
\{\mathbf{X}_{\mathrm{on}},
\mathbf{X}_{\mathrm{on\_ap}},
\mathbf{X}_{\mathrm{ap}},
\mathbf{X}_{\mathrm{ap\_off}},
\mathbf{X}_{\mathrm{off}}\}.
\end{equation}

Each frame is independently processed by the shared GAFPE module to produce geometry-aware representations. 

Given a facial state
$k\!\in\!\{\mathrm{on},\mathrm{on\_ap},\mathrm{ap},\mathrm{ap\_off},\mathrm{off}\}$,
the corresponding point cloud is represented as $\mathbf{X}_{k}=\{\mathbf{p}_{k}^{(i)}\}_{i=1}^{N_k}$, where $N_k$ denotes the number of points.

\subsubsection{Landmark-Guided Probabilistic Sampling.}

First, we perform Landmark-Guided Probabilistic Sampling (LGS) over the inputs to guide the model toward ME-sensitive facial regions. Each point is sampled with a probability determined by its distance to the nearest facial landmark, so that points closer to facial landmarks are more likely to be selected while preserving the overall facial geometry. The sampled point cloud is then encoded by a frozen Sonata \cite{wu2025sonata} backbone into point-wise features $\mathbf{F}_k$. 

\subsubsection{Geometry-Aware Latent Construction.}
To enable efficient geometric feature refinement while preserving local spatial structures, the extracted point features are serialized into an ordered sequence using a space-filling curve: $\mathbf{F}^{s}_{k} = \Pi(\mathbf{F}_{k})$, where $\Pi(\cdot)$ denotes the serialization operator that maps 3D coordinates to a 1D sequence, approximately preserving spatial locality.
The serialized features are then processed by serialized attention, yielding:
\begin{equation}
\mathbf{A}_{k}
=
\mathrm{Softmax}\!\left(
\frac{\mathbf{F}^{s}_{k}\mathbf{W}_{Q}
(\mathbf{F}^{s}_{k}\mathbf{W}_{K})^{\top}}
{\sqrt{d}}
\right)
\mathbf{F}^{s}_{k}\mathbf{W}_{V}
+
\mathbf{F}^{s}_{k},
\end{equation}
where $\mathbf{A}_{k}=\{\mathbf{a}_{k}^{(i)}\}_{i=1}^{N_k}$. By employing serialized encoding, GAFPE efficiently extracts geometry-aware representations.

\subsubsection{Spatial Regularization.}
Finally, to convert the sparse 3D point representation into a spatially continuous latent representation suitable for diffusion modeling, we regularize the point-wise features into a fixed-size vector using grid pooling. Specifically, the point cloud is partitioned into regular voxels, and features within each voxel are aggregated as:
\begin{equation}
\mathbf{z}_{k}^{(g)}
=
\max_{\mathbf{p}_{k}^{(i)}\in\mathcal{V}_{g}}
\phi(\mathbf{a}_{k}^{(i)}),
\qquad
\mathbf{Z}_{k}
=
\{\mathbf{z}_{k}^{(g)}\}_{g=1}^{G},
\end{equation}
where $\phi(\cdot)$ denotes a linear projection, $\mathcal{V}_{g}$ is the $g$-th voxel, and $G$ is the total number of voxels. Empty voxels are zero-filled, producing dense features with fixed spatial resolution.

\subsection{ME Intensity Transition Conditioning}

Different from existing sample-generation-oriented DDPMs \cite{zhang2023adding}, which guide the reverse diffusion process with externally specified conditions for sample synthesis, the proposed State Transition Conditioning Network (STCN) conditions diffusion on the intrinsic intensity evolution of MEs. Specifically, STCN learns intensity transition cues from two successive facial states (both with lower intensity than the apex state) within the same ME sequence and leverages them to guide the reverse process.

Formally, given the representations $\mathbf{Z}_{\mathrm{low}}$ and $\mathbf{Z}_{\mathrm{high}}$ extracted by GAFPE from two successive facial states of the same ME sequence, where $\mathbf{Z}_{\mathrm{low}}$ denotes the lower-intensity state (\emph{Onset} or \emph{Offset}) and $\mathbf{Z}_{\mathrm{high}}$ denotes the corresponding higher-intensity state (\emph{Onset\_Apex} or \emph{Apex\_Offset}) toward the apex, STCN constructs the query, key and value as: 
$\mathbf{Q} = \mathbf{Z}_{\mathrm{low}}+\mathbf{P}_{\mathrm{low}}$,
$\mathbf{K} = \mathbf{Z}_{\mathrm{high}}+\mathbf{P}_{\mathrm{high}}$,
$\mathbf{V} = \mathbf{Z}_{\mathrm{high}}$, 
where $\mathbf{P}_{\mathrm{low}}$ and $\mathbf{P}_{\mathrm{high}}$ are learnable positional embeddings generated from the corresponding voxel coordinates. Cross-attention is independently performed in the two streams using shared parameters. In each stream, the lower-intensity state serves as query and the subsequent state as key and value:
\begin{equation}
\mathbf{C}
=
\mathrm{Softmax}
\!\left(
\frac{\mathbf{Q}\mathbf{K}^{\top}}
{\sqrt{d}}
\right)
\mathbf{V},
\end{equation}
where each voxel in the lower-intensity state selectively attends to informative geometric features in the subsequent facial state that capture facial variations toward the apex. The resulting representation $\mathbf{C}_{\mathrm{on}}$ and $\mathbf{C}_{\mathrm{off}}$ therefore encodes geometric transition cues from lower-intensity states toward the higher-intensity apex state.

\subsection{Apex Perturbation: State-Wise Forward Noising}

MdDiff models micro-dynamics through progressive multi-scale corruption of the apex representation followed by intensity-guided reconstruction. Specifically, voxel-wise Gaussian noise is injected according to a predefined noise schedule, with the corruption level determined by the sampled timestep $t$, reaching pure noise at $t=T$.

Given the apex representation
$\mathbf{Z}_{\mathrm{ap}}
=
\{\mathbf{z}_{\mathrm{ap}}^{(g)}\}_{g=1}^{G}$
produced by GAFPE, where
$\mathbf{z}_{\mathrm{ap}}^{(g)}$
denotes the latent feature of the $g$-th voxel, the corresponding noisy representation at diffusion timestep $t$ is denoted by
$\mathbf{Z}_{\mathrm{ap}}^{t}
=
\{\mathbf{z}_{\mathrm{ap}}^{t,(g)}\}_{g=1}^{G}$.
Following the standard DDPM formulation, the apex representation is progressively corrupted according to a predefined variance schedule
$\{\beta_t\}_{t=1}^{T}$,
where
$\mathbf{Z}_{\mathrm{ap}}^{0}
=
\mathbf{Z}_{\mathrm{ap}}$
and
$\mathbf{Z}_{\mathrm{ap}}^{T}$
approaches an isotropic Gaussian distribution. The noisy representation at timestep $t$ can be sampled from the clean representation as:
\begin{equation}
\mathbf{z}_{\mathrm{ap}}^{t,(g)}
=
\sqrt{\bar{\alpha}_t}\,
\mathbf{z}_{\mathrm{ap}}^{(g)}
+
\sqrt{1-\bar{\alpha}_t}\,
\boldsymbol{\epsilon}^{(g)},
g=1,\ldots,G.
\end{equation}

\subsection{Apex Reconstruction: Conditioned Denoising}

Following the standard DDPM formulation, the reverse process of MdDiff approximates the intractable posterior induced by the forward process through a parameterized Markov transition. Existing diffusion models typically parameterize this transition by predicting the injected Gaussian noise. Under this formulation, TADN is optimized for noise prediction, which encourages the network to learn noise-related features rather than micro-dynamic representations. Therefore, we explore an alternative parameterization that aligns the denoising objective with micro-dynamic representation learning. MdDiff reparameterizes the reverse diffusion process by directly predicting the clean apex representation. Specifically, given the noisy apex representation $\mathbf{Z}_{\mathrm{ap}}^{t}$, TADN predicts $\hat{\mathbf{Z}}_{\mathrm{ap}}^{0}$ as $\hat{\mathbf{Z}}_{\mathrm{ap}}^{0}=\mathrm{TADN}\!\left(\mathbf{Z}_{\mathrm{ap}}^{t},t,\mathbf{C}\right)$, where $\mathbf{C}$ denotes the conditional feature from STCN. 

This reformulation remains consistent with DDPM theory. Specifically, the forward process defines the prior distribution $q(\mathbf{Z}_{\mathrm{ap}}^{t}\mid\mathbf{Z}_{\mathrm{ap}}^{0})=\mathcal{N}\!\left(\sqrt{\bar{\alpha}_{t}}\mathbf{Z}_{\mathrm{ap}}^{0},(1-\bar{\alpha}_{t})\mathbf{I}\right)$, from which the posterior transition $q(\mathbf{Z}_{\mathrm{ap}}^{t-1}\mid\mathbf{Z}_{\mathrm{ap}}^{t},\mathbf{Z}_{\mathrm{ap}}^{0})$ is uniquely determined once the clean representation $\mathbf{Z}_{\mathrm{ap}}^{0}$ is known. Consequently, the predicted clean representation can be uniquely converted into the corresponding noise estimate:
\begin{equation}
\hat{\boldsymbol{\epsilon}}
=
\frac{
\mathbf{Z}_{\mathrm{ap}}^{t}-\sqrt{\bar{\alpha}_{t}}\,\hat{\mathbf{Z}}_{\mathrm{ap}}^{0}
}
{\sqrt{1-\bar{\alpha}_{t}}},
\end{equation}
demonstrating that direct estimation of $\hat{\mathbf{Z}}_{\mathrm{ap}}^{0}$ yields an equivalent parameterization for approximating the posterior. 

\section{Training and Inference}

\subsection{Training and Optimization} 
As illustrated in Figure~\ref{fig:framework}, during training, MdDiff follows the standard DDPM strategy by randomly sampling a timestep $t$ at each iteration, applying multi-scale noise perturbations to the apex representation. 
The training objective consists of a discriminative loss and two reconstructive losses. The former promotes discriminative representations for MER, while the latter provides dense supervision for dynamic modeling.

\subsubsection{Discriminative Objective.}
For the class-imbalanced 4DME dataset, we employ a class-balanced cross-entropy loss, assigning larger weights to underrepresented categories:
\begin{equation}
\mathcal{L}_{\mathrm{dis}}
=
-\sum_{c=1}^{C}
w_c\,y_c
\log p_c.
\end{equation}

For CoMA, standard cross-entropy loss is employed.

\subsubsection{Reconstructive Objective.}

Following the proposed parameterization, TADN is optimized to reconstruct the clean apex representation. For the onset-to-apex stream, the reconstruction objective is defined as: 
\begin{equation}
\mathcal{L}_{\mathrm{on}}
=
\mathbb{E}_{t,\mathbf{Z}_{\mathrm{ap}}^{0},\mathbf{C}_{\mathrm{on}}, \boldsymbol{\epsilon}}
\!\left[
\left\|
\mathbf{Z}_{\mathrm{ap}}^{0}
-
\mathrm{TADN}(\mathbf{Z}_{\mathrm{ap}}^{t},t,\mathbf{C}_{\mathrm{on}})
\right\|^2
\right].
\end{equation}
Similarly, the offset-to-apex stream is optimized by: 
\begin{equation}
\mathcal{L}_{\mathrm{off}}
=
\mathbb{E}_{t,\mathbf{Z}_{\mathrm{ap}}^{0},\mathbf{C}_{\mathrm{off}}, \boldsymbol{\epsilon}}
\!\left[
\left\|
\mathbf{Z}_{\mathrm{ap}}^{0}
-
\mathrm{TADN}(\mathbf{Z}_{\mathrm{ap}}^{t},t,\mathbf{C}_{\mathrm{off}})
\right\|^2
\right].
\end{equation}

\subsubsection{Total Training Objective.} 
The total objective is: 
\begin{equation}
\mathcal{L}=(1-\lambda)\mathcal{L}_{\mathrm{dis}}+\frac{\lambda}{2}\left(\mathcal{L}_{\mathrm{on}}+\mathcal{L}_{\mathrm{off}}\right),
\end{equation}
where $\lambda\in[0,1]$ balances the two objectives.

\subsection{One-Step Inference}
The iterative denoising process of conventional DDPMs is designed for generation tasks, where starting from pure Gaussian noise $\mathbf{x}_T$ enables sample synthesis independent of existing observations \cite{karras2022elucidating,deja2022analyzing}.
In contrast, MdDiff performs inference by fixing the timestep to $t=t^{*}$. 
The apex representation is deterministically perturbed with a fixed noise sample and then reconstructed in one step. This selects an effective operating point in the learned noise-representation space while preserving the training-consistent architecture. 

\begin{figure*}[t]
  \centering
  \includegraphics[width=\textwidth]{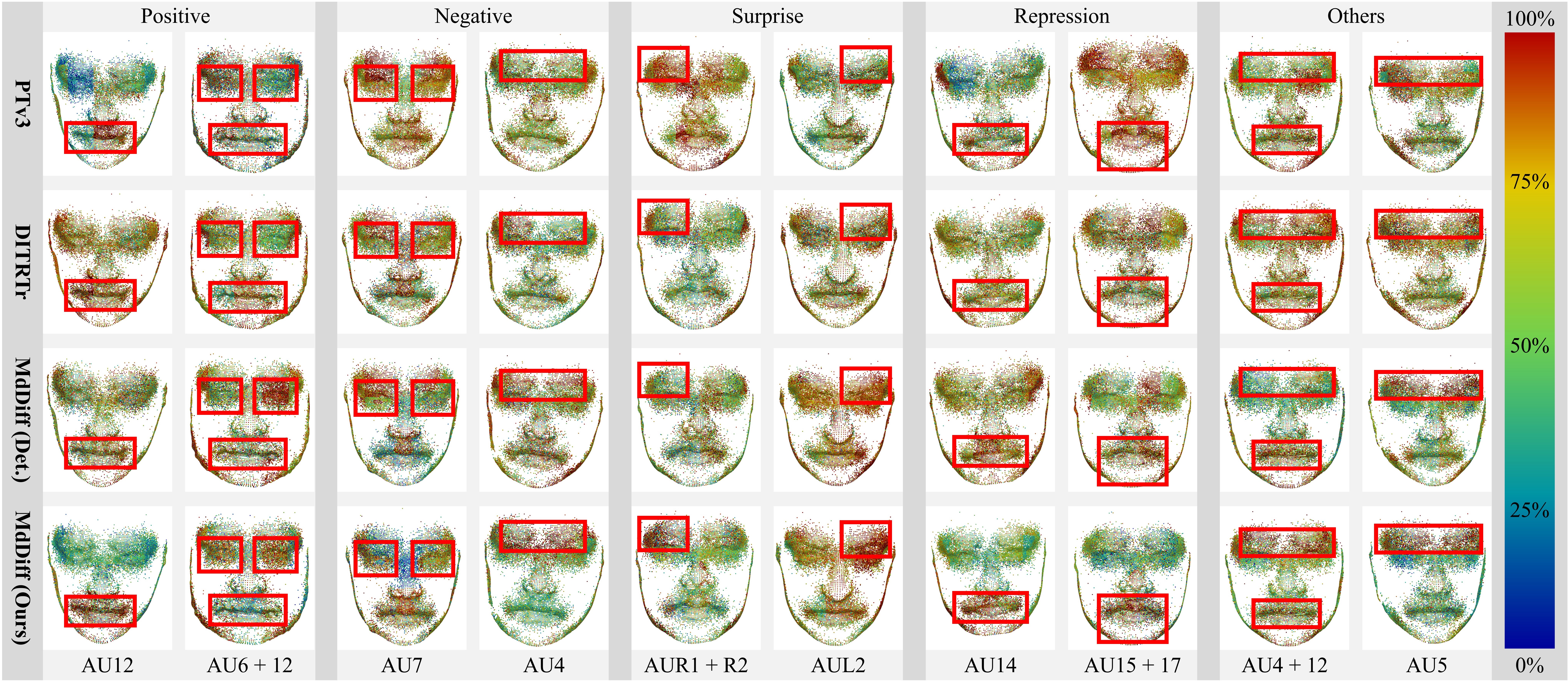}
  \caption{Visualization of onset-apex differences across methods on the 4DME dataset. For each method, the point-wise $\ell_2$ distance between features extracted prior to grid pooling of the apex and onset states is computed as $\lVert \mathbf{a}_{\mathrm{ap}}^{(i)} - \mathbf{a}_{\mathrm{on}}^{(i)} \rVert_2$ and visualized by color from blue (low) to red (high). The corresponding Action Units (AUs) are annotated below each example, and AU-related facial regions are emphasized with red boxes.}
    \label{fig:au_visual}
\end{figure*}

\section{Experiments}
\subsection{Experimental Settings}
\subsubsection{Datasets and Evaluation Protocol}

Experiments are conducted on the 4DME \cite{li20224dme} and CoMA \cite{ranjan2018generating} benchmarks. 4DME serves as the primary benchmark for 4DMER, while CoMA is adopted following \cite{wei2025latentmag} to evaluate performance under larger facial deformations.
Following previous work \cite{wei2025temporal}, we adopt 5-fold subject-independent cross-validation and report Macro-F1 (F1) and Accuracy (Acc). 

\subsubsection{Implementation Details}

The weight for the reconstructive loss is set to $\lambda=0.2$. The inference diffusion timestep $t^{*}$ is set to $400$ for 4DME and $200$ for CoMA. Both hyperparameters are determined by grid search. 

\subsection{Effectiveness of Diffusion-Based Dynamic Modeling}

To evaluate the proposed diffusion-based dynamic modeling, we compare MdDiff with both non-DDPM and conventional DDPM-style baselines. 
For non-diffusion baselines (\textbf{N-DDPM}), we consider two variants: (1) replacing TADN with conventional temporal models while removing all diffusion components, and (2) \textbf{MdDiff (Det.)}, which preserves the MdDiff architecture but replaces diffusion reconstruction with deterministic apex regression relying solely on STCN transition cues.
For diffusion baselines (\textbf{DDPM}), we implement standard DDPM-style variants following the standard noise parameterization and iterative reverse denoising, including the standard DDPM with full reverse iterations (\textbf{MdDiff (DDPM)}) and DDIM-accelerated variants \cite{song2020denoising}, where classification features are extracted from the final denoising step.

\subsubsection{Qualitative: Feature Difference Visualization.}

As shown in Figure~\ref{fig:au_visual}, overall, MdDiff produces more spatially concentrated and semantically aligned high-response regions than other methods. MdDiff (Det.) also attempts to selectively focus on specific facial regions, but its responses are often inaccurate and less concentrated. In contrast, PTv3 and DITRTr generally produce highly dispersed and less precisely localized responses. For example, for Positive expressions annotated with AU6+12, MdDiff emphasizes both the periocular and mouth regions. These results suggest that diffusion-based dynamic modeling can enhance the model's sensitivity to fine-grained dynamic differences.

\begin{table}[t]
  \centering
  \small
  \setlength{\tabcolsep}{4pt}
  \begin{tabular}{llcccc}
    \toprule
    \multirow{2.5}{*}{Type} & \multirow{2.5}{*}{Method} & \multicolumn{2}{c}{4DME} & \multicolumn{2}{c}{CoMA} \\
    \cmidrule(lr){3-4} \cmidrule(lr){5-6}
    & & F1 $\uparrow$ & Acc $\uparrow$ & F1 $\uparrow$ & Acc $\uparrow$ \\
    \midrule
    \multirow{4}{*}{N-DDPM}
    & GAFPE + LSTM    & 39.52 & 46.76 & 43.12 & 41.67 \\
    & GAFPE + TCN     & 38.15 & 44.91 & 40.55 & 43.75 \\
    & GAFPE + TF      & 41.28 & 43.52 & 42.06 & 40.28 \\
    & MdDiff (Det.)   & 43.12 & 50.93 & 45.24 & 45.83 \\
    \midrule
    \multirow{6}{*}{DDPM}
    & MdDiff (DDIM-5)  & 45.10 & 53.24 & \underline{47.85} & \underline{48.61} \\
    & MdDiff (DDIM-10) & 46.20 & 54.63 & 45.68 & 46.53 \\
    & MdDiff (DDIM-20) & \underline{48.52} & 56.02 & 47.33 & 47.22 \\
    & MdDiff (DDIM-50) & 48.15 & \underline{56.48} & 46.85 & 47.92 \\
    & MdDiff (DDPM)    & 44.80 & 52.78 & 46.12 & 46.53 \\
    & MdDiff (Ours)    & \textbf{49.33} & \textbf{57.41} & \textbf{48.27} & \textbf{49.31} \\
    \bottomrule
  \end{tabular}
  \caption{Effectiveness of diffusion-based dynamic modeling. Comparison with conventional temporal modeling methods, a deterministic MdDiff baseline, and conventional iterative-denoising-based MdDiff variants.}
  \label{tab:diffusion_effectiveness}
\end{table}

\begin{table}[t]
  \centering
  \small
  \setlength{\tabcolsep}{4pt}
  \begin{tabular}{cll cc cc}
    \toprule
    \multirow{2.5}{*}{Type} & \multirow{2.5}{*}{Year} & \multirow{2.5}{*}{Method}
    & \multicolumn{2}{c}{4DME} & \multicolumn{2}{c}{CoMA} \\
    \cmidrule(lr){4-5} \cmidrule(lr){6-7}
    & & & F1 $\uparrow$ & Acc $\uparrow$ & F1 $\uparrow$ & Acc $\uparrow$ \\
    \midrule
    \multirow{6}{*}{PC}
    & 2017 & PointNet & 31.27 & 39.35 & 34.45 & 36.11 \\
    & 2019 & DGCNN    & 37.31 & 46.76 & \underline{46.15} & \underline{47.22} \\
    & 2021 & PSTNet   & 29.67 & 45.37 & 43.57 & 45.14 \\
    & 2021 & GDANet   & 28.51 & 34.26 & 31.88 & 34.03 \\
    & 2021 & PCT      & 35.51 & 40.28 & 41.55 & 43.06 \\
    & 2024 & PTv3     & \underline{40.95} & \underline{52.78} & 35.96 & 38.89 \\
    \cmidrule(lr){1-7}
    \multirow{3}{*}{ME}
    & 2025 & MiHF-Tr  & 32.02 & 42.59 & 39.24 & 40.97 \\
    & 2025 & DITRTr   & 32.87 & 34.72 & 44.82 & 45.83 \\
    & 2026 & MdDiff (Ours) & \textbf{49.33} & \textbf{57.41} & \textbf{48.27} & \textbf{49.31} \\
    \bottomrule
  \end{tabular}
  \caption{Comparison with existing methods on the 4DME and the CoMA datasets. PC denotes representative point cloud modeling methods, and ME refers to ME-specific methods.}
  \label{tab:overall_performance}
\end{table}

\begin{figure*}[t]
  \centering
  \includegraphics[width=\textwidth]{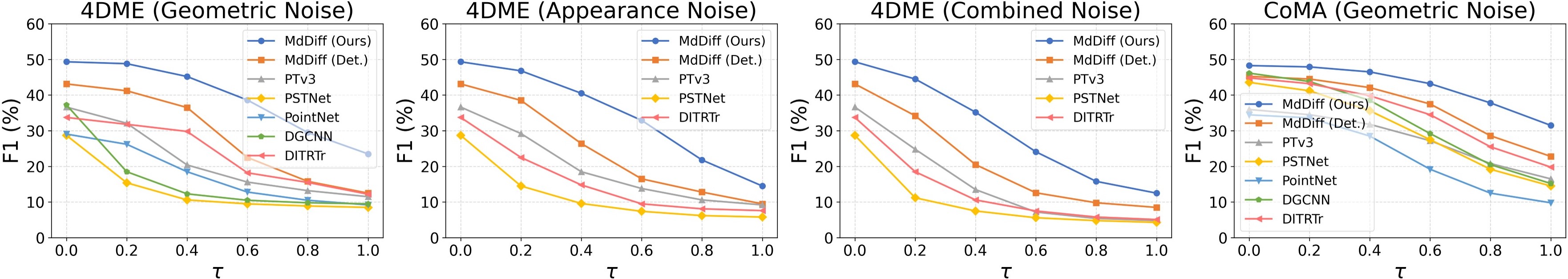}
  \caption{Robustness comparison under geometric and appearance perturbations on 4DME and CoMA. For each registered facial point cloud, geometric noise is independently added to each point coordinate as $\tilde{\mathbf{p}}^{(i)}=\mathbf{p}^{(i)}+\boldsymbol{\epsilon}^{(i)}$, where $\boldsymbol{\epsilon}^{(i)}\sim\mathcal{N}(\mathbf{0},\tau\mathbf{I})$. Appearance perturbation applies Gaussian noise with the same variance to both point-wise RGB values and normal directions. Combined noise simultaneously perturbs point coordinates, colors, and normals. All methods are evaluated using the same noise realizations at each noise level. Since CoMA contains no appearance attributes, only geometric noise is considered.}
    \label{fig:robustness}
\end{figure*}

\subsubsection{Quantitative: Recognition Results.}

As shown in Table~\ref{tab:diffusion_effectiveness}, MdDiff achieves the best Macro-F1 score and accuracy on both datasets. Among the non-DDPM baselines, conventional temporal models yield lower results, indicating that direct aggregation of frame-wise features is insufficient for capturing fine-grained dynamics. Compared with MdDiff (Det.), MdDiff improves the Macro-F1 score on 4DME from 43.12\% to 49.33\%, ruling out model capacity as the primary source of improvement. 
DDIM-accelerated variants also underperform MdDiff, with the optimal number of inference steps varying across datasets. Moreover, the full DDPM-style implementation generally achieves the worst performance among DDPM-based methods, suggesting that representations from intermediate denoising steps preserve favorable facial details for effective micro-dynamic learning. 

\begin{table}[t]
  \centering
  \small
  \setlength{\tabcolsep}{6pt}
  \begin{tabular}{ccc cccc}
    \toprule
    \multirow{2.5}{*}{LGS} & \multirow{2.5}{*}{GAFPE} & \multirow{2.5}{*}{STCN} & \multicolumn{2}{c}{4DME} & \multicolumn{2}{c}{CoMA} \\
    \cmidrule(lr){4-5} \cmidrule(lr){6-7}
    & & & F1 $\uparrow$ & Acc $\uparrow$ & F1 $\uparrow$ & Acc $\uparrow$ \\
    \midrule
    - & - & - & 40.36 & 50.93 & 40.58 & 42.36 \\
    \checkmark & - & - & 41.02 & 51.39 & 41.17 & 43.06 \\
    \checkmark & \checkmark & - & \underline{44.50} & \underline{53.24} & \underline{43.12} & \underline{43.75} \\
    \checkmark & \checkmark & \checkmark & \textbf{49.33} & \textbf{57.41} & \textbf{48.27} & \textbf{49.31} \\
    \bottomrule
  \end{tabular}
  \caption{Ablation study on the main components of MdDiff. GAFPE is replaced by a PointNet backbone, while removing STCN results in unconditional reconstruction.}
  \label{tab:all_ablation}
\end{table}

\subsection{Evaluation of Noise Robustness}

As shown in Figure~\ref{fig:robustness}, performance decreases for all methods as the noise level increases. MdDiff exhibits an overall slower degradation trend, demonstrating stronger robustness to input noise. Compared with MdDiff (Det.), MdDiff retains a clear advantage, ruling out architecture alone as the source of its robustness. MdDiff also degrades more gradually than DITRTr, suggesting that point-cloud-based dynamic modeling is less sensitive to noise perturbations. 

\subsection{Comparison with Existing Methods}

We compare MdDiff with representative point-cloud backbones and the latest MER counterparts on the 4DME and CoMA datasets. As reported in Table~\ref{tab:overall_performance}, the point cloud baselines include PointNet \cite{qi2017pointnet}, DGCNN \cite{wang2019dynamic}, PSTNet \cite{fan2021pstnet}, GDANet \cite{xu2021learning}, PCT \cite{guo2021pct}, and PTv3 \cite{wu2024point}. We also compare with recent micro-expression-specific methods, including MiHF-Tr \cite{wei2025multi} and DITRTr \cite{wei2025temporal}. 
For point cloud baselines, PSTNet retains its original architecture, while the remaining methods process five registered ME key frames independently and aggregate their features via temporal mean pooling. For the 2D ME method MiHF-Tr, meshes were projected into 2D images. The results demonstrate the superiority of the proposed diffusion-based micro-dynamic modeling over both conventional point-cloud modeling and implicit spatio-temporal modeling methods.

\begin{table}[t]
  \centering
  \small
  \setlength{\tabcolsep}{1.5pt}
  \begin{tabular}{lcccc}
    \toprule
    Method             & \# Params (M) & FPS     & Infer (ms) & Mem (GB) \\
    \midrule
    PCT                & 4.96        & 1.96    & 509.60    & 1.15 \\
    PTv3               & 40.12       & 4.46    & 224.07    & 3.94 \\
    DITRTr             & 12.93       & 102.45  & 9.76      & 0.19 \\
    \midrule
    GAFPE+TF           & 10.75       & 4.68    & 213.66    & 1.84 \\
    \midrule
    MdDiff (DDIM-20)   & 12.84       & 2.22    & 449.69    & 1.91 \\
    MdDiff (DDIM-50)   & 12.84       & 1.31    & 763.31    & 1.90 \\
    MdDiff (DDPM)      & 12.84       & 0.09    & 10743.51  & 1.91 \\
    \midrule
    MdDiff (Ours)      & 12.84       & 4.02    & 248.92    & 1.85 \\
    \bottomrule
  \end{tabular}
  \caption{Complexity comparison of methods and baselines on the 4DME dataset under identical experimental settings.}
  \label{tab:complexity_compare_simple}
\end{table}

\subsection{Ablation Analysis}

As shown in Table~\ref{tab:all_ablation}, MdDiff with all components achieves the best performance, while removing any component degrades performance, demonstrating that each component is essential. The performance drop caused by removing STCN verifies the importance of intensity transition cues for diffusion-based reconstruction. Furthermore, replacing GAFPE with a simple point cloud encoder degrades the quality of the learned latent representations. The performance degradation caused by removing LGS can be attributed to the introduction of expression-irrelevant regional noise. 

\subsection{Comparison of Computational Overhead}

As shown in Table~\ref{tab:complexity_compare_simple}, MdDiff achieves the best overall performance while maintaining inference efficiency comparable to non-DDPM methods, outperforming conventional iterative-denoising-based baselines. Although DITRTr is more efficient, its 2D projection leads to the loss of 3D geometry.

\section{Conclusion}
In this paper, we revisit conditional DDPMs from the perspective of denoising conditions and reveal their potential for 4D micro-expression dynamic modeling. We propose an intensity-guided reconstruction paradigm that explicitly models ME dynamics by reconstructing high-intensity states from low-intensity observations. Based on this, we propose the Micro-Dynamic Diffusion (MdDiff) framework, which models ME intensity evolution through diffusion reconstruction while retaining the DDPM noise formulation and enabling efficient one-step inference. Extensive experiments demonstrate the effectiveness of the proposed diffusion-based micro-dynamic modeling strategy, with MdDiff achieving competitive performance.

\section*{Acknowledgments}
This work was supported by the Research Council of Finland (former Academy of Finland) Academy Professor project EmotionAI (grants 336116, 359894), Research Fellow project (371019), HPC project FaceCanvas (grant number 364905), InfoTech, the University of Oulu \& Research Council of Finland Profi 7 (grant 352788), and EU HORIZON-MSCA-SE-2022 project ACMod (grant 101130271).

\bibliography{aaai2027}


\end{document}